\documentclass[conference]{IEEEtran}
\IEEEoverridecommandlockouts
\usepackage[style=ieee, maxnames=6, url=false, doi=false, isbn=false, eprint=false]{biblatex}
\usepackage{amsmath,amssymb,amsfonts}
\usepackage{algorithmic}
\usepackage{enumitem}
\usepackage{graphicx}
\usepackage{textcomp}
\usepackage{xcolor}
\usepackage{makecell}
\usepackage{multirow}
\usepackage{pifont}
\usepackage{subcaption}
\usepackage[normalem]{ulem}
\usepackage{xspace}
\newcommand{\ourwork}{LIME\xspace}
\usepackage[a4paper, total={184mm,239mm}]{geometry}
\def\BibTeX{{\rm B\kern-.05em{\sc i\kern-.025em b}\kern-.08em
    T\kern-.1667em\lower.7ex\hbox{E}\kern-.125emX}}
\begin{document}

% \title{Chiplet-Aware LIF Membrane State Compression for Efficient SNN Deployment
% }

\title{LIME: \uline{LI}F Compression and \uline{M}icro-architecture Design for \uline{E}fficient SNN-Chiplet Deployment}

\author{
\IEEEauthorblockN{Ram Subramanian Iyer\IEEEauthorrefmark{1},
Anubhab\IEEEauthorrefmark{1},
Pramit Kumar Pal\IEEEauthorrefmark{1},
Arnab Raha\IEEEauthorrefmark{2},
Abhishek Moitra\IEEEauthorrefmark{1}}
\IEEEauthorblockA{\IEEEauthorrefmark{1}\textit{School of Electrical Engineering and Computer Science, Washington State University}, Pullman, WA, USA \\
%\{ram, anubhab, pramit, abhishek\}@univ.edu
}
\IEEEauthorblockA{\IEEEauthorrefmark{2}\textit{Intel}, Santa Clara, CA, USA \\
%arnab@org.com
}
}

% \author{\IEEEauthorblockN{1\textsuperscript{st} Ram Subramanian Iyer}
% \IEEEauthorblockA{\textit{dept. name of organization (of Aff.)} \\
% \textit{name of organization (of Aff.)}\\
% City, Country \\
% email address or ORCID}
% \and
% \IEEEauthorblockN{2\textsuperscript{nd} Anubhab .}
% \IEEEauthorblockA{\textit{dept. name of organization (of Aff.)} \\
% \textit{name of organization (of Aff.)}\\
% City, Country \\
% email address or ORCID}
% \and
% \IEEEauthorblockN{3\textsuperscript{rd} Pramit Kumar Pal}
% \IEEEauthorblockA{\textit{dept. name of organization (of Aff.)} \\
% \textit{name of organization (of Aff.)}\\
% City, Country \\
% email address or ORCID}
% \and
% \IEEEauthorblockN{4\textsuperscript{th} Arnab Raha}
% \IEEEauthorblockA{\textit{dept. name of organization (of Aff.)} \\
% \textit{name of organization (of Aff.)}\\
% City, Country \\
% email address or ORCID}
% \and
% \IEEEauthorblockN{5\textsuperscript{th} Abhishek Moitra}
% \IEEEauthorblockA{\textit{dept. name of organization (of Aff.)} \\
% \textit{name of organization (of Aff.)}\\
% City, Country \\
% email address or ORCID}}
% \and
% \IEEEauthorblockN{6\textsuperscript{th} Given Name Surname}
% \IEEEauthorblockA{\textit{dept. name of organization (of Aff.)} \\
% \textit{name of organization (of Aff.)}\\
% City, Country \\
% email address or ORCID}
% }

\maketitle 

\begin{abstract}

As Spiking Neural Networks (SNNs) scale to handle complex tasks, their escalating parameter and compute demands necessitate chiplet-based implementations. However, chiplet-based SNN deployment incurs two distinct challenges attributed to the leaky-integrate-and-fire (LIF) activation: 1) substantial memory requirements for membrane state storage across timesteps, 2) inter-chiplet communication entailed during membrane state updates. Prior SNN optimizations largely target monolithic hardware, overlooking algorithm-chiplet co-design. Chiplet research is centered around artificial neural network (ANN) implementations and dataflow optimizations, neglecting the SNN-specific LIF storage and communication overhead. To this end, we propose \ourwork, a chiplet-aware LIF compression and architecture optimization framework that minimizes membrane state memory and inter-chiplet communications for LIF operations. \ourwork exploits spatial redundancy of neuron membrane states to achieve extreme compression with negligible accuracy loss. A complementary chiplet micro-architecture integrates a \texttt{CoDec} module to compress and decompress membrane states at runtime, reducing LIF memory requirements and inter-chiplet traffic.
% Unlike previous monolithic and chiplet-based methods, CLIF tackles both membrane state memory and latency constraints, significantly reducing memory footprint and communication latency simultaneously. 
Experimental results show that our method matches or outperforms the accuracy of uncompressed models and prior state-of-the-art approaches while surpassing them in memory footprint and communication latency reduction. On the spike-driven transformer with Imagenet-100 dataset, \ourwork achieves 32$\times$ lower membrane state memory and a 3$\times$ higher area-efficiency (TOPS/mm$^2$), at 0.24\% higher accuracy compared to the baseline without \ourwork optimization.
\end{abstract}


\section{Introduction}
 Deploying advanced neural models in edge environments requires navigating strict power and memory limitations amid a growing demand for automated systems \cite{bringmann2021automated, passarotto2026edge}. These physical constraints have accelerated the co-evolution of low-power artificial intelligence algorithms and energy-efficient hardware accelerators \cite{kee2022low, li2026algorithm}. Spiking Neural Networks (SNNs) have emerged as a highly promising solution to this challenge, offering natural compatibility with ultra-low-power budgets \cite{roy2019towards, kundu2021hire, rathi2023exploring} through their event-driven spike processing across discrete timesteps. At every timestep, Leaky-Integrate and Fire (LIF) neurons accumulate incoming spikes and update the membrane states of individual neurons to perform non-linear activation operations. Driven by recent breakthroughs training methodologies \cite{choi2026star, yu2024advancing}, improved model architectures \cite{jiang2026mpd, yao2023spike} and expanded task formulations, SNNs have scaled to demanding, large-scale workloads. This scaling however has significantly increased the parameter, computation and memory demands necessitating new hardware deployment paradigms.

% Consequently, the primary challenge has shifted toward bridging the hardware-software divide and developing optimized co-design frameworks to map and deploy these highly capable, scaled SNNs onto low-power edge accelerators.

% \par However, scaling SNNs to maintain competitive accuracy often incurs heavy Leaky Integrate-and-Fire (LIF) memory footprints and intensive Network-on-Interposer (NoI) traffic to shuttle individual membrane states, creating severe memory and communication bottlenecks. 

Extensive research in SNN hardware accelerator development have yielded dedicated neuromorphic processors such as Intel Loihi \cite{davies2018loihi}, IBM TrueNorth \cite{akopyan2015truenorth}, and various in-memory computing (IMC) architectures \cite{wan2022compute, moitra2024memory, li2023input, dalgaty2024mosaic, li2026algorithm}. While these platforms achieve remarkable energy-efficiency, they are fundamentally constrained by their monolithic chip architectures. As SNN topologies scale in depth and complexity, their compute and memory requirements grow rapidly, posing severe scalability challenges for monolithic hardware designs. Chiplet-based architectures \cite{smith202411, smith2024realizing} have emerged as a highly promising paradigm wherein a large design is divided into multiple smaller silicon dies distributed over an interposer. This maximizes yield, while achieving energy-efficient deployment at scale.

\begin{figure}[t]
    \centering
     \includegraphics[width=0.9\linewidth]{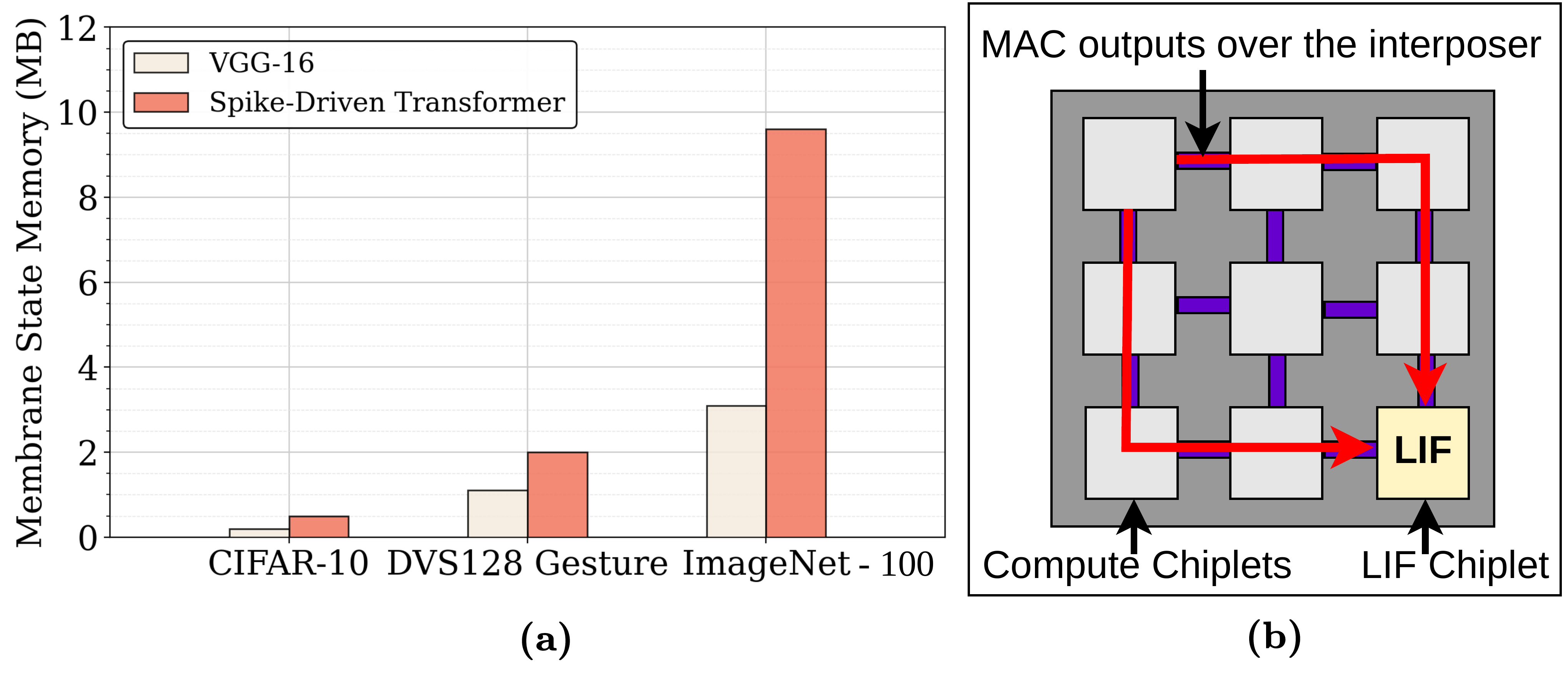}
    \caption{Figure showing (a) LIF membrane state memory scaling with increasing complexity of datasets, (b) communication bottlenecks from interposer-based MAC routing.}
    \label{fig:cnn vs transformer}
\end{figure}

\begin{figure}[t]
    \centering
    \includegraphics[width=0.9\linewidth]{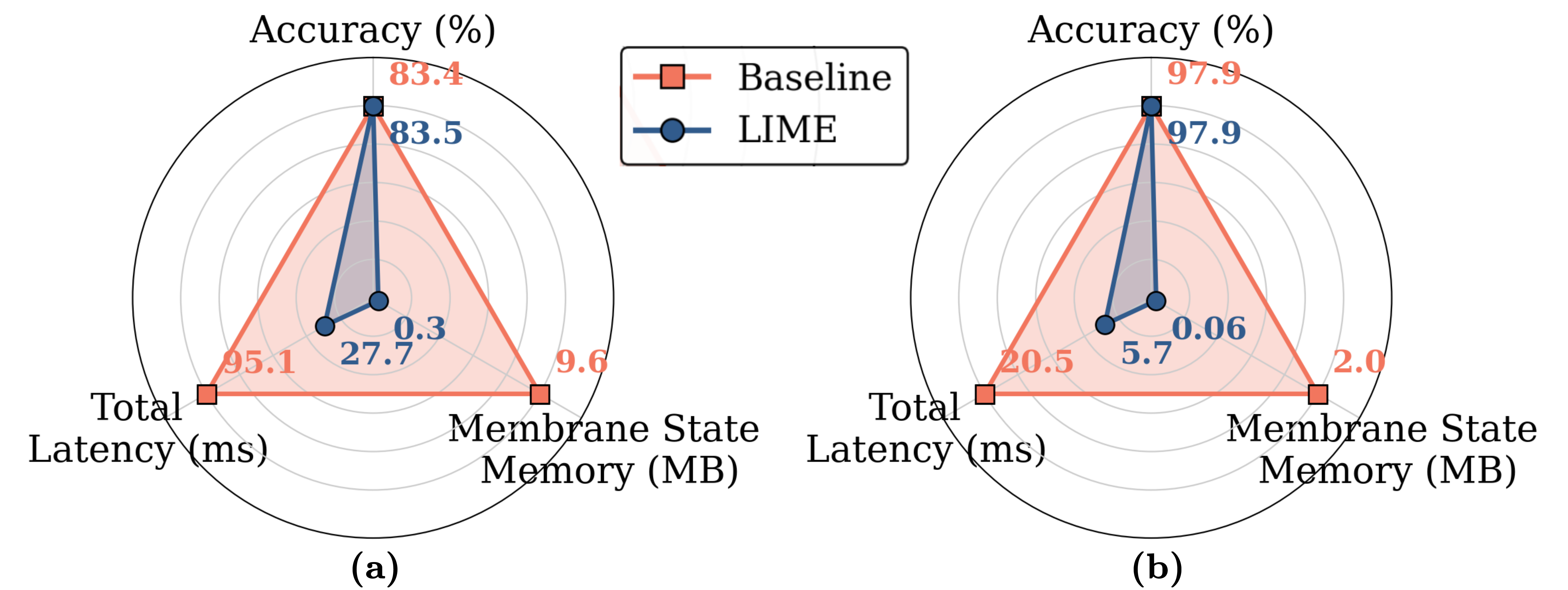}
    \caption{Figure summarizing the accuracy, membrane state memory and total latency results of baseline and LIME on (a) ImageNet-100 and (b) DVS128 Gesture dataset.}
    \vspace{-6mm}
    \label{fig:radial plot}
\end{figure}

\par However, implementing SNNs on chiplet architectures incur significant memory and communication bottleneck \cite{lu2026spikelet, pal2026distil}. As shown in Fig.~\ref{fig:cnn vs transformer}(a), membrane-state memory grows sharply with task complexity and network scale. This trend is observed across both VGG-16-SNN and the Spike-Driven Transformer, with the latter requiring substantially more memory because of its larger neuron population. This leads to significant on-chip area overhead. Additionally, as seen in Fig. \ref{fig:cnn vs transformer}(b), in order to update the membrane state values, the multiply-accumulate (MAC) outputs are required to be communicated to the LIF chiplet over the interposer. As interposer-based communication is significantly slower compared to on-chip communication, chiplet-based SNNs incur a huge communication bottleneck. Recent chiplet-based SNN accelerators, such as DISTIL \cite{pal2026distil} and SpikeLet \cite{lu2026spikelet}, improve execution latency and hardware utilization through optimized mapping, dataflow, and management of LIF-memory and compute resources. However, these approaches do not reduce the inherent storage requirements of LIF membrane states. Instead, they merely manage how these states are stored and accessed during execution. Consequently, these approaches retain a fundamental tradeoff between LIF memory capacity and execution latency. Provisioning more LIF memory reduces latency, whereas sharing limited memory resources increases data movement and latency. 

\par To this end, we propose \ourwork, a unified algorithm-architecture co-design framework that combines LIF membrane-state compression with a chiplet-aware hardware architecture to jointly reduce LIF memory requirements and interposer traffic while preserving model accuracy. At the algorithmic level, \ourwork exploits spatial locality among neuron membrane states to encode them into compact representations. At runtime, a local \texttt{CoDec} module compresses these states before storing them in LIF memory or transmitting them over the interposer and reconstructs them before LIF activation in subsequent timesteps. Consequently, \ourwork stores and communicates only compact representations rather than the full membrane states of individual neurons. The key contributions of this work are as follows:

\vspace{-0.7mm}
\begin{enumerate}
\item We propose \ourwork, an algorithmic LIF membrane-state compression method that jointly optimizes storage efficiency and SNN inference accuracy, directly reducing the inherent LIF-memory requirements.

\item We design a local \texttt{CoDec} architecture that efficiently realizes \ourwork through runtime compression and decompression. By storing and transmitting only compressed membrane-state representations, the architecture minimizes interposer traffic and LIF-memory access overhead during neuron-state updates.

\item We comprehensively evaluate the \ourwork methodology and the \ourwork+\texttt{CoDec} architecture across transformer-based SNNs using both frame-based and event-driven vision datasets, including ImageNet-100 and DVS128 Gesture. Our hardware evaluation spans multiple chiplet-system scales and includes comparisons with state-of-the-art designs, demonstrating the effectiveness and scalability of \ourwork. As shown in Fig. \ref{fig:radial plot}, across all datasets, \ourwork achieves more than 16$\times$ and 2$\times$ reduction in membrane state memory and total latency, respectively at iso-accuracy compared to baseline SNNs without LIF compression.
\end{enumerate}

% While DISTIL \cite{} focuses on developing SNN-based chiplet implementations, SpikeLet \cite{} proposes interconnect optimization and spatial-temporal parallel dataflow to minimize the latency. 

% these works are focused towards optimizing  architectural solutions towards mapping SNNs  none of the  prior works have focused on mitigating the 

% the LIF memory required by new transformer architecutres can be go upto 50MB incurring a high on-chip area overhead. 

% They suffer from constrained on-chip memory capacity and diminishing manufacturing yields as die sizes approach the reticle limit, restricting their deployment flexibility for edge workloads.

\section{Background}
\subsection{Leaky Integrate-and-Fire Neuron in SNN}
\label{sec:2.1}
SNNs enable efficient neuromorphic computation by processing data as sparse, binary spikes. In SNNs, temporal computation relies on encoding inputs into sparse spike sequences over a defined temporal window. During each discrete timestep, incoming spikes undergo spatial multiply-accumulate (MAC) operations with the layer's synaptic weights. To perform the non-linear activations and to capture the temporal dynamics, SNNs employ Leaky Integrate-and-Fire (LIF) neurons. The operational dynamics of LIF neurons at the inference phase can be summarized into a three-stage process, namely update, firing, and the reset stage. \textbf{Update Stage:} This is the first stage of the process. Let LIF neurons in the $l$-th layer have membrane potential matrix $U_l^t$ at timestep $t$. $U_l^t$ is updated as,
\begin{align}
U_l^t = W_l \cdot S_{l}^t + \lambda U_l^{t-1},
\end{align}
where $W_l$ is the weight matrix, $S_{l}^t$ is the input spike matrix to layer $l$ at timestep $t$, $U_l^{t-1}$ is the residual membrane potential matrix from the previous timestep, and $\lambda \in [0,1]$ is the leakage factor that simulates potential decay. \textbf{Firing Stage:} In this stage, the output spike matrix $S_{l+1}^t$ is determined by comparing $U_l^t$ with a predefined threshold $v_{th}$ as: 
\begin{align}
S^t_{l+1} = 
\begin{cases} 
1 & U_l^t > v_{th} \\ 
0 & \text{otherwise}.
\end{cases}
\end{align}
\textbf{Reset Stage:} The membrane states ($U_l^t$) of firing neurons are reset, while those of non-firing neurons are retained. The resulting states are carried forward to the next timestep.

\subsection{Integrated-LIF Module Architecture}
\label{sec:integrated_LIF}

%\vspace{-2mm}
\begin{figure}[h!]
    \centering
    \includegraphics[width=0.8\linewidth]{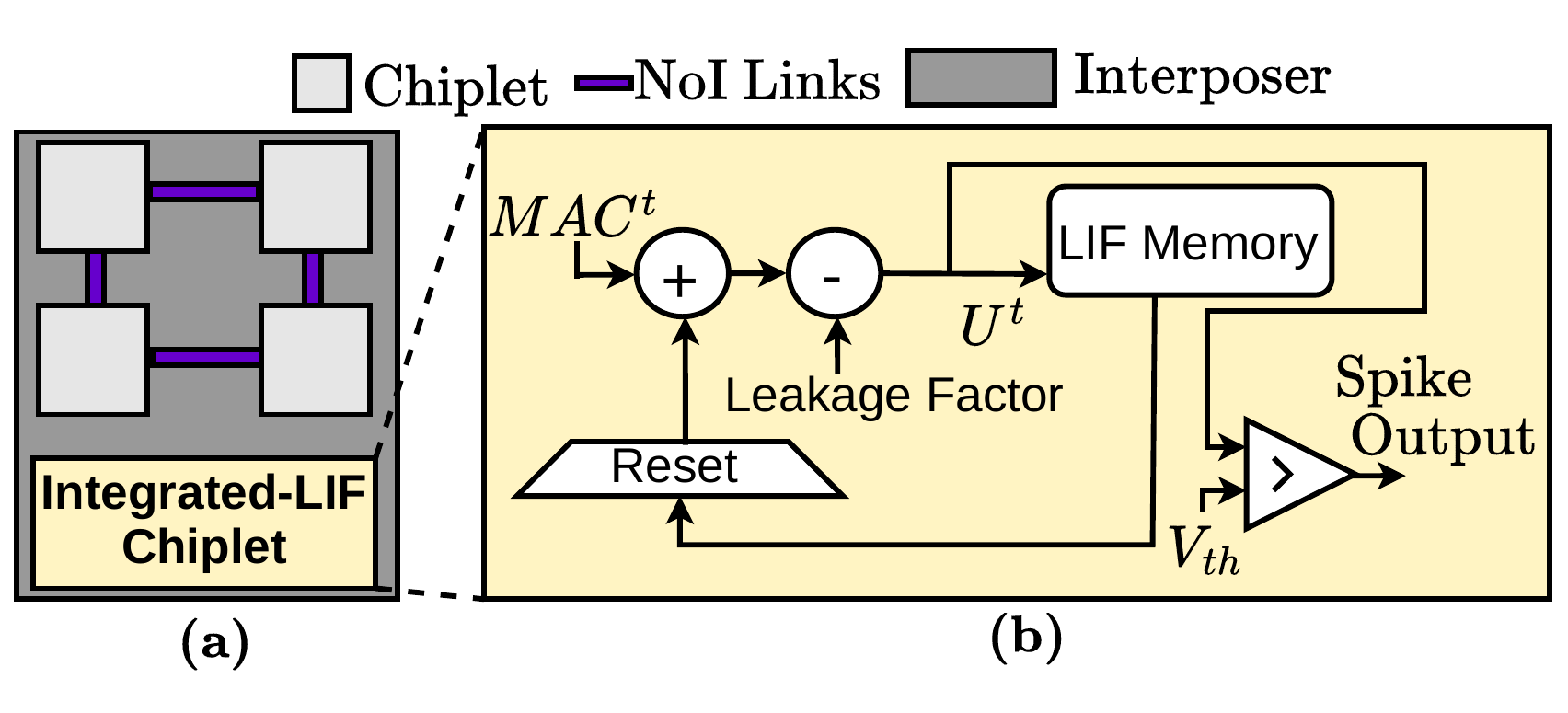}
    \caption{Figure showing (a) chiplet system architecture with multiple compute chiplets and an Integrated-LIF chiplet (b) architecture of the Integrated-LIF chiplet.}
    \label{fig:integrated-lif}
\end{figure}

\par State-of-the-art works such as SpikeSim \cite{moitra2023spikesim} have proposed an Integrated-LIF architecture for monolithic accelerators. Fig. \ref{fig:integrated-lif}(a) shows the direct adaptation of the Integrated-LIF architecture for chiplet-based systems. Here, the system contains multiple compute chiplets mapping the SNN synaptic weights for MAC computations and an Integrated-LIF module. The Integrated-LIF, shown in Fig. \ref{fig:integrated-lif}(b) consists of an SRAM cache-based LIF memory and other necessary logic circuits to perform comparison, reset and memory access operations for the LIF activation. The LIF memory stores the membrane potentials for each layer across timesteps. During inference, individual compute chiplets send the MAC outputs corresponding to every neuron mapped to the shared Integrated-LIF chiplet over the Network-on-Interposer (NoI) at every timestep. The resulting spikes are routed back over the NoI to the compute chiplets hosting the subsequent layer. 

\vspace{-5pt}

\section{\ourwork Methodology}
% In this section, we describe the details of our proposed Compressed Leaky Integrate-and-Fire module for membrane state compression and decompression, and subsequently how we enhance the memory-area ratio of LIF tiles on a chiplet level. 

% Fig.~\ref{clif} illustrates the overall concept of CLIF. Unlike conventional LIF models (Fig.~\ref{clif} (a)) that maintain dedicated membrane state variables for every individual neuron, CLIF decouples spatial-temporal integration from local state storage by utilizing a group-level compressed representation (Fig.~\ref{clif} (b))

\subsection{Locality-aware LIF Membrane State Compression}
\label{sec:3.1}

Unlike conventional LIF that maintains dedicated membrane states for every individual neuron, \ourwork compresses the membrane states of neighboring neurons in a SNN layer into a compressed representation after each timestep, which is stored to and fetched from the LIF memory for temporal processing. 

\vspace{-3mm}
\begin{figure}[htbp]
    \centering
    \includegraphics[width=0.75\linewidth]{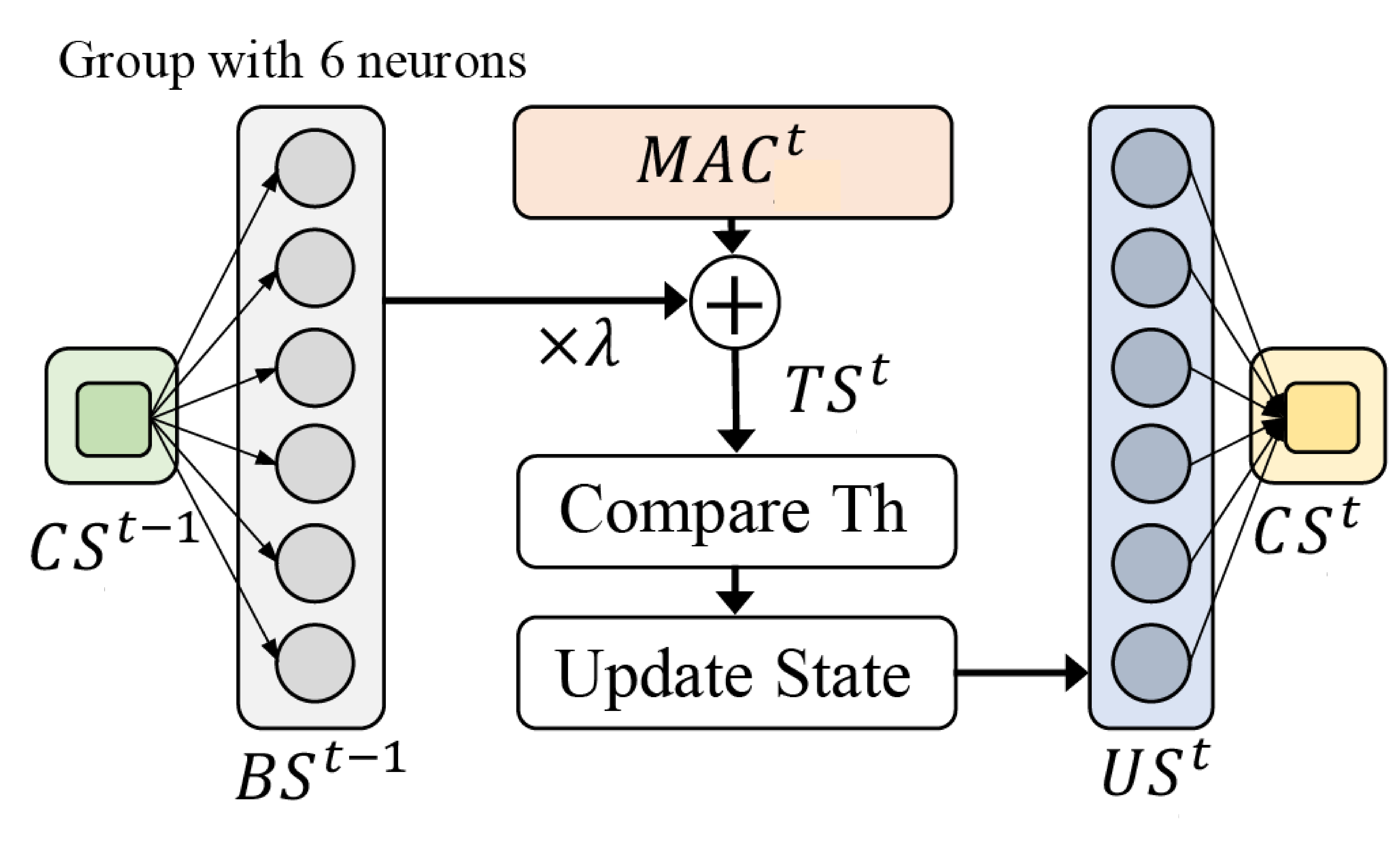}
    \caption{Membrane state compression method in \ourwork.}
    \label{fig:clif}
\end{figure}

\par \noindent\textbf{Execution Flow:} 
In \ourwork, given a compression factor $F$, the $N$ neurons in a layer are consecutively divided into $G=N/F$ groups. Fig. \ref{fig:clif} shows an example with 6 neurons in a group $g\in G$. For a particular neuron group at timestep $t$, the compressed membrane potential state ($CS^{t-1}$) of the previous timestep $t-1$ is fetched from the LIF memory, decompressed and broadcast to its constituent neurons, producing the broadcast membrane states ($BS^{t-1}$). In parallel, for timestep $t$, the spatial MAC output of the neurons in the group is computed from the incoming binary spikes to form $MAC^t$. The transient membrane potentials are then computed as 

\begin{equation}
    TS^t = \lambda BS^{t-1} + MAC^t.
\end{equation}

where $\lambda$ denotes the membrane-potential leak factor. Each transient membrane potential is compared with the firing threshold ($V_{\mathrm{th}}$) to generate the corresponding output spike ($S_l^t$). Neurons that fire are reset, while the remaining neurons retain their transient values, producing the updated membrane states ($US^t$). Rather than storing these states individually, the compression function (discussed in Equation \ref{eq:compression}) aggregates ($US^t$) into a new compressed representation $CS^t$ for the next timestep. The same execution flow is followed for every neuron group ($g$) in the layer. \ourwork therefore alternates between broadcasting compressed group states and aggregating updated neuron states, preserving temporal dynamics while reducing persistent membrane state storage.

\begin{figure}[h!]
    \centering
    \includegraphics[width=0.8\linewidth]{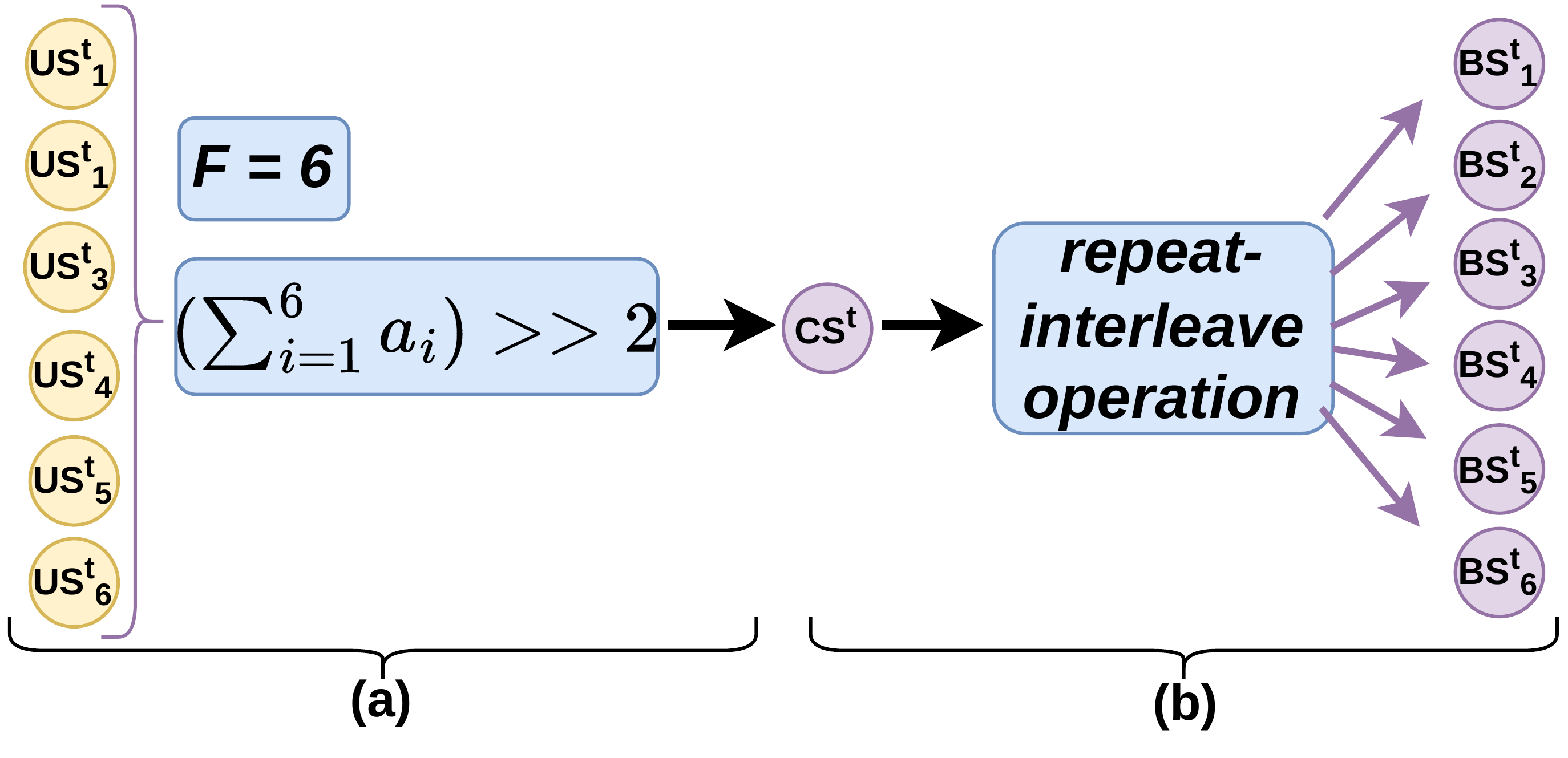}
    \caption{Figure showing \ourwork's (a) average pooling-based compression (b) decompression operation with a factor $F=6$.}
    \vspace{-6mm}
    \label{function}
\end{figure}

\noindent\textbf{Compression and Decompression Function:} As demonstrated in Fig.~\ref{function}, the compression function $\mathcal{C}(.)$ follows an average pooling. Given a compression factor $F$, the membrane state of a particular neuron group at timestep $t$ is compressed as
\begin{equation}
CS^t = \mathcal{C}(US_i^t) = \frac{1}{F}\sum_{i=1}^{F}US_i^t,
\label{eq:compression}
\end{equation}
where each neuron group has $F$ neurons, $CS^t$ is the compressed membrane state and $US_i^t$ is the individual membrane state of the $i$-th neuron in the neuron group at timestep $t$. For hardware efficiency, $F$ is constrained to a power of two, enabling group-wise aggregation using simple adders and division by $F$ through a $\log_2(F)$-bit right shift.

\par As shown in Fig. \ref{function}(b), to broadcast a compressed state within a neuron group, the group-level state $CS^t$ is replicated across all $F$ neurons. This operation requires no arithmetic hardware, as a fan-out routing network directly connects the compressed-state register output to the temporal-integration inputs of the corresponding $F$ parallel neurons.

\par \textbf{Finetuning for Accuracy Improvement:} While the integration of the \ourwork module significantly reduces persistent memory overhead, the group-wise state approximation inherently introduces membrane state noise that can shift the temporal dynamics and degrade accuracy. To compensate for this noise and adapt the network to the compressed state representations, we fine-tune the SNN for a small number of epochs on the full training dataset. This process requires fewer than 10\% of the epochs needed to train the SNN from scratch and is performed entirely offline, introducing no inference-time latency or hardware overhead.

\subsection{\texttt{CoDec} Module}

\par
\begin{figure}[htbp]
    \centering
    \includegraphics[width=0.8\linewidth]{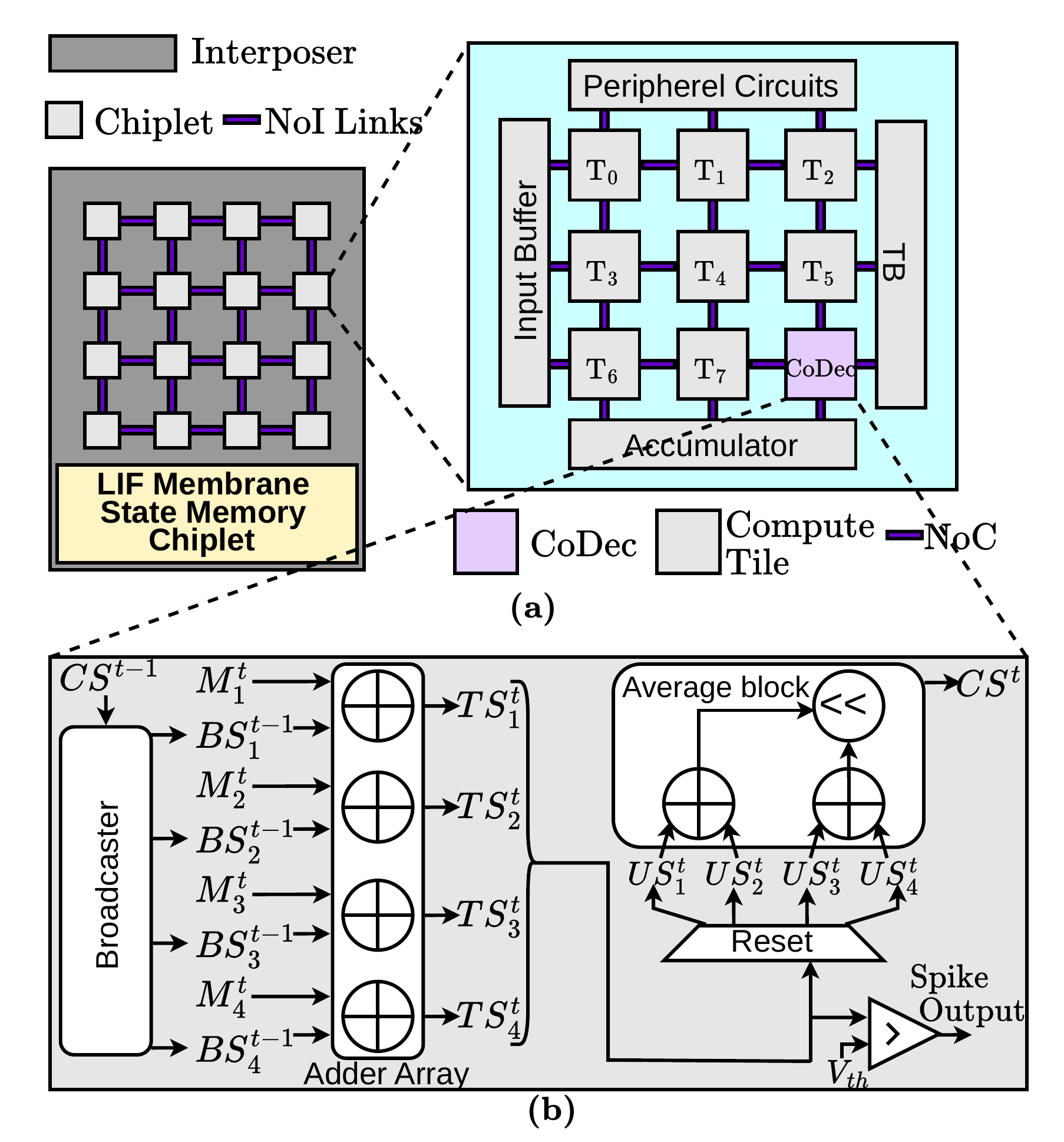}
    \caption{Figure shows the (a) LIME integrated multi-chip chiplet system and (b) the LIF compression-decompression and spike processing of the \texttt{CoDec} module.}
    \label{fig:chiplet}\vspace{-4mm}
\end{figure}

 To physically realize the \ourwork's compression and decompression described in Sec~\ref{sec:3.1}, we develop the \texttt{CoDec} module integrated locally within the compute chiplet as shown in  Fig.~\ref{fig:chiplet}. The chiplet system (Fig.~\ref{fig:chiplet}(a)) contains individual compute chiplets and a universal \texttt{LIF membrane state memory} chiplet, connected with a network on interposer (NoI). The compute chiplets perform two critical operations 1) computing the MAC on input spikes and synaptic weights using $N_T$ compute tiles and 2) dynamic compression-decompression of membrane states using the \texttt{CoDec} module. The  \texttt{CoDec} module is also responsible for updating membrane states and generating output spikes that are to be propagated to the subsequent layer. The compressed states are fetched and stored into the \texttt{LIF membrane state memory} chiplet. Unlike the integrated LIF chiplet explained in Section \ref{sec:integrated_LIF}, the \texttt{LIF membrane state memory} chiplet is only a memory chiplet without any additional hardware logic for LIF activation. 

The \texttt{CoDec} module shown in Fig. \ref{fig:chiplet}(b) operates in a stage-wise manner as explained below. Here $t-1$ and $t$ denote the previous and current timesteps, respectively.

% \vspace{-3mm}

\noindent \textbf{Stage 0 - Compressed State fetch:} For each neuron group, the \texttt{CoDec} retrieves the single compressed membrane state $CS^{t-1}$ corresponding to the previous timestep by issuing a read to the \texttt{LIF membrane state memory} chiplet over the NoI. \textbf{Stage 1 - Decompress/Broadcast:} The \texttt{broadcaster} copies $CS^{t-1}$ onto $F$ parallel membrane states as $BS_1^{t-1},...,BS_F^{t-1}$. This does not incur additional computational overhead. \textbf{Stage 2 - MAC Addition:} The MAC values $M_1^t,....,M_F^t$ corresponding to each neuron in a group are added to the broadcast states of the corresponding neurons by the \texttt{Adder Array} resulting in transient membrane states $TS_1^t,....,TS_F^t$. \textbf{Stage 3 - Spike and reset:} Each transient membrane state is compared against the threshold voltage $V_{th}$ to determine spike outputs. Transient states of firing neurons are reset while the non-firing neurons states are retained. This yields $F$ individual updated membrane states $US_1^t,....,US_F^t$. The spike outputs are sent to the consecutive SNN layer for further processing. \textbf{Stage 4 - Compress:} The updated membrane states of the particular neuron group are compressed to a single membrane state $CS^t$ by the average block. This operation utilizes a shifter-based mean computation as explained in Section \ref{sec:3.1}. \textbf{Stage 5 - State write-back:} $CS^t$ is written back over the NoI to the \texttt{LIF membrane state memory} chiplet, ready to be fetched again for processing in timestep $t+1$. Evidently, stage 0 and 5 entail NoI communications to fetch and store the compressed states, respectively across timesteps. 

\begin{figure}[h!]
    \centering
    \includegraphics[width=0.8\linewidth]{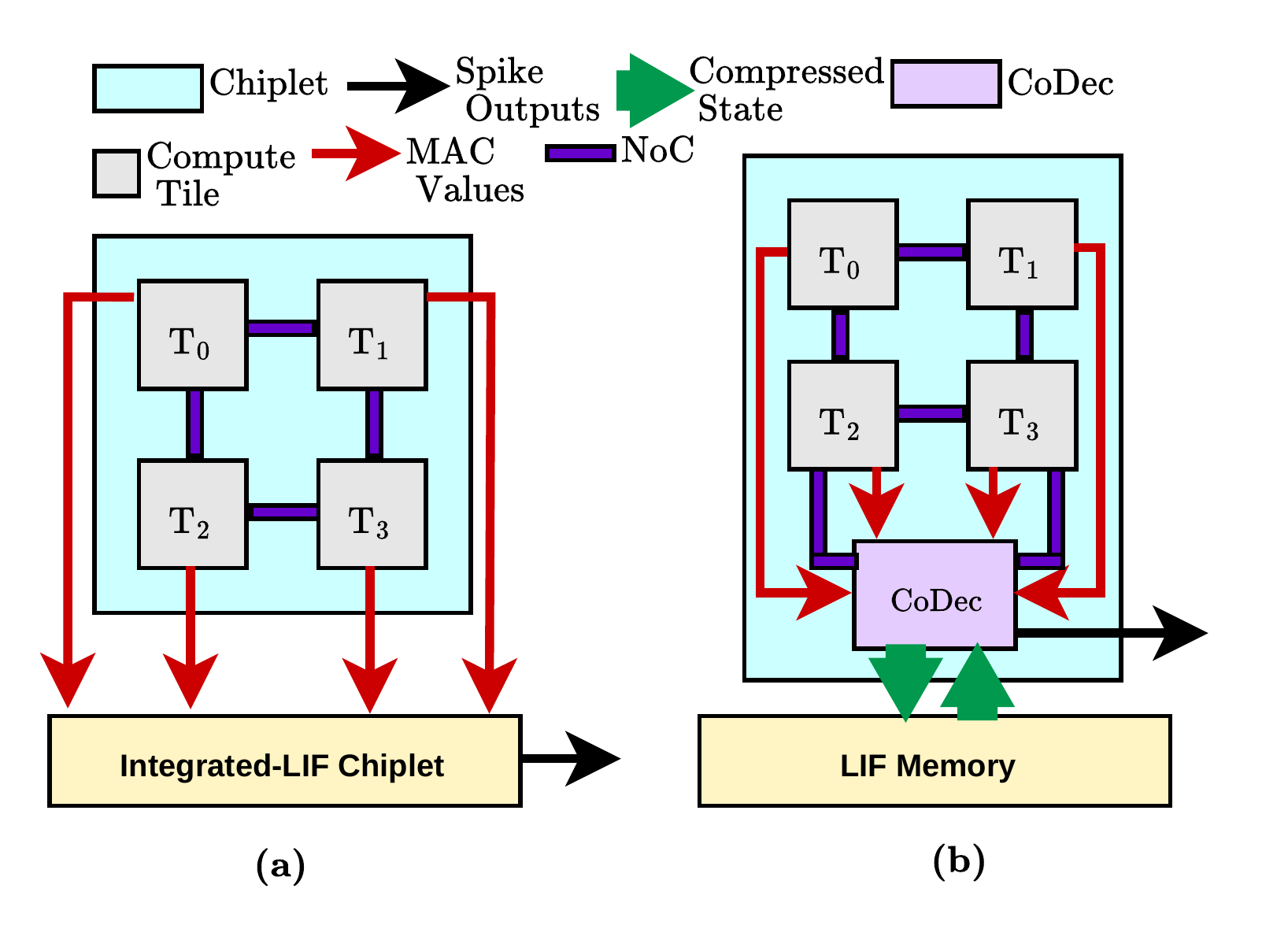}
    \caption{Figure showing the communication overhead of (a) Integrated-LIF chiplet architecture and (b) \ourwork.}
    \vspace{-3mm}
    \label{fig:codec_memory_chiplet}
\end{figure}

Fig.~\ref{fig:codec_memory_chiplet} illustrates how the \ourwork architecture reduces NoI communication relative to the conventional Integrated-LIF architecture described in Section~\ref{sec:integrated_LIF}. Integrated-LIF requires $F$ NoI transfers for each neuron group at every timestep, whereas \ourwork requires only two transfers for the entire group, substantially reducing communication latency. The local \texttt{CoDec} module within each compute chiplet compresses the membrane states of all neurons in a group and communicates only their compact representation. Consequently, full membrane-state transfers remain local to the chiplet, while only compressed states traverse the NoI.

\section{Experiments and Analyses}

\begin{figure*}[htbp]
    \centering
    \includegraphics[width=0.91\linewidth]{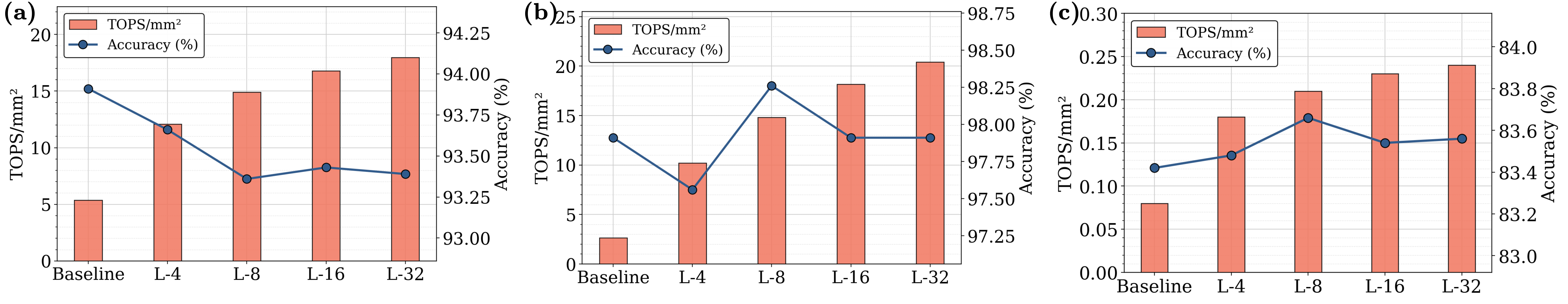}
    \caption{Compute density (TOPS/mm$^2$) vs. accuracy trade-off for \ourwork-optimized SNNs against the baseline on (a) CIFAR-10, (b) DVS128 Gesture, and (c) ImageNet-100. L-$F$ denotes \ourwork optimization with compression factor $F \in \{4, 8, 16, 32\}$.}
    \vspace{-4mm}
    
    % Compute density and accuracy evaluation of \ourwork-Transformer against the baseline. (a) CIFAR 10, (b) DVS128 Gesture and (c) ImageNet-100 depict the trade-off between area efficiency (TOPS/$mm^2$) and accuracy for the \ourwork-Transformer under varying compression factors ($F \in \{4, 8, 16, 32\}$. L-$F$ denotes LIME variant with compression factor $F$.
    \label{fig:acc}
\end{figure*}

\begin{figure*}[htbp]
    \centering
    \includegraphics[width=0.9\linewidth]{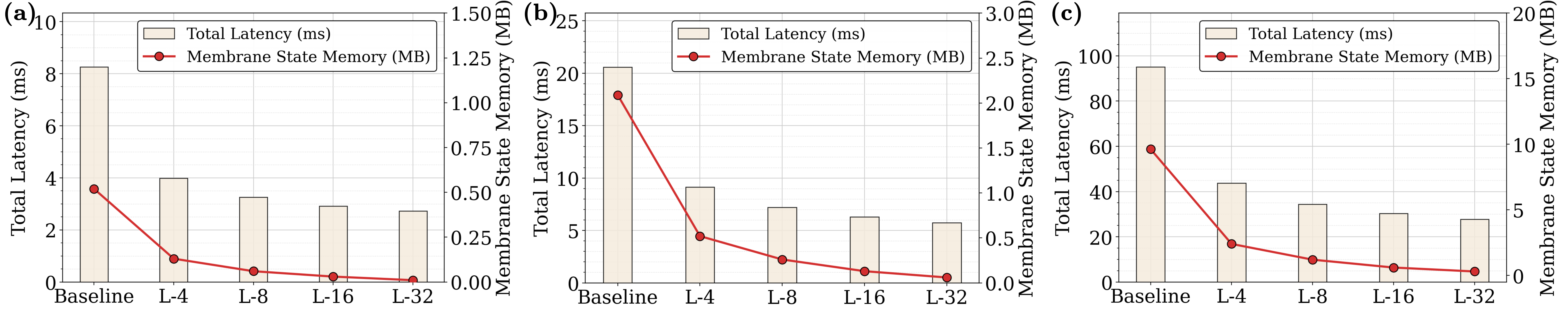}
    \caption{Total latency and LIF membrane-state memory footprint of the baseline and \ourwork variants ($F \in {4,8,16,32}$) on (a) CIFAR-10, (b) DVS128Gesture, and (c) ImageNet-100.}
    \vspace{-5mm}
    \label{fig:latency}
\end{figure*}

\subsection{Experimental Setup}
\label{sec:exp_setup}

\begin{table}[htbp]
\vspace{-3mm}
\caption{List of datasets and corresponding spike-driven transformer SNN \cite{yao2023spike} parameters.}
\begin{center}
\resizebox{0.48\textwidth}{!}{%
\begin{tabular}{|c|c|c|c|c|}
\hline
\textbf{\makecell{Dataset}}  & \textbf{\makecell{Image \\ Dimension}} & \textbf{\makecell{\# Encoder \\ Blocks}} & \textbf{\makecell{Channel \\ Dimension}} & \textbf{\makecell{Timesteps}}\\
% \cline{2-4} 
\hline
%\textbf{}  & & \\
%\hline
ImageNet-100 \cite{deng2009imagenet} & 224 $\times$ 224 & 8 & 384 & 4 \\
\hline
CIFAR 10 \cite{alex2009learning} &  32 $\times$ 32 & 2 & 256 & 4  \\
\hline
DVS128 Gesture \cite{amir2017low} & 128 $\times$ 128 & 4 & 256 & 10 \\
\hline
% \multicolumn{5}{|c|}{\textbf{Training Hyperparameters}} \\
% \hline
%  & \textbf{\makecell{Batch \\ Size}} & \textbf{\makecell{\# Epochs}} & \textbf{\makecell{Learning \\ Rate}} & \textbf{\makecell{Optimizer}} \\
% \hline
% ImageNet-100 & 64 & 300 & 5e-4 & LAMB \cite{you2019large} \\
% \hline
% CIFAR 10 &  64  & 300 & 3e-4 & AdamW \cite{loshchilov2017decoupled}  \\
% \hline
% DVS128 Gesture & 16 & 200 & 2e-3 & LAMB \\
% \hline
\end{tabular}
}
\vspace{-2mm}
\label{tab:data table}
\end{center}
\end{table}

% \begin{table}[htbp]
% \caption{List of training hyperparameter used for different datasets}
% \begin{center}
% \resizebox{0.48\textwidth}{!}{%
% \begin{tabular}{|c|c|c|c|c|}
% \hline
% \textbf{\makecell{Dataset}}  & \textbf{\makecell{Image \\ Dimension}} & \textbf{\makecell{\# Encoder \\ Blocks}} & \textbf{\makecell{Channel \\ Dimension}} & \textbf{\makecell{Timesteps}}\\
% % \cline{2-4} 
% \hline
% %\textbf{}  & & \\
% %\hline
% ImageNet-100  & 224 $\times$ 224 & 8 & 384 & 4 \\
% \hline
% CIFAR 10  &  32 $\times$ 32 & 2 & 256 & 4  \\
% \hline
% DVS128 Gesture & 128 $\times$ 128 & 4 & 256 & 10 \\
% \hline
% \end{tabular}
% %
% }
% \label{tab:training table}
% \end{center}
% \end{table}

\noindent \textbf{Datasets and SNN Model:} As shown in Table \ref{tab:data table}, we validate \ourwork using state-of-the-art spike-driven transformer SNN \cite{yao2023spike} trained on frame-based (CIFAR-10, ImageNet-100) and event-driven (DVS128 Gesture) datasets.
\textbf{Baseline:} The baseline is defined as an SNN without any LIF membrane state compression implemented on the integrated LIF chiplet architecture (discussed in Section \ref{sec:integrated_LIF}). \textbf{\ourwork-optimized SNNs:} The \ourwork-based SNNs are created by applying membrane state compression on a pretrained traditional SNN without membrane state compression and finetuning for 30 epochs ($<10\%$ of the total epochs required to train the SNN from scratch). For inference, the compressed SNNs are then implemented on \ourwork's chiplet architecture with the \texttt{LIF membrane state memory} chiplet to store compressed membrane states and the \texttt{CoDec} module integrated into each compute chiplets. 

\begin{table}[h!]
\caption{Chiplet system parameters for evaluation.}
\begin{center}
%\resizebox{0.48\textwidth}{!}{%
\begin{tabular}{|c|c|}
\hline
\multicolumn{2}{|c|}{\textbf{Chiplet Parameters}} \\
\hline
Device, Crossbar Size & 2-bit ReRAM, 128$\times$128 \\
\hline
\# Tiles ($N_T$) / \# Crossbars-per-Tile & 8 / 10\\
\hline
NoC bus-width / NoI bus-width & 16 $bits$ / 128 $bits$ \\
\hline
NoC frequency  / NoI frequency & 4 $GHz$ / 1.15 $GHz$ \\
\hline
\end{tabular}
%%
%}
\vspace{-4mm}
\label{tab:chiplet table}
\end{center}
\end{table}

For a fair comparison, both the baseline and LIME-optimized SNNs, are implemented with the same compute chiplet and interconnect parameters as shown in Table \ref{tab:chiplet table}. We adopt ReRAM to remain consistent with the hardware substrates used in prior works \cite{chen2018neurosim,moitra2023spikesim,pal2026distil}. However, LIME is compute-substrate agnostic, as its membrane-state compression and the \texttt{CoDec} module can be integrated across diverse compute technologies. \textbf{Hardware Evaluation:} We conduct all hardware evaluations using a 32-nm CMOS technology. Computation and communication latencies are estimated using CiMLoop \cite{andrulis2024cimloop} and BookSim \cite{jiang2013detailed}, respectively. We synthesize the \texttt{CoDec} module using Synopsys Design Compiler to evaluate its area, power, and latency. \textbf{Hardware Overhead of the \texttt{CoDec} Module:} We find that the area overhead of the \texttt{CoDec} module increases linearly with the compression ratio $F$. The area is mainly dominated by the adders in the \textit{Adder Array} and the \textit{Average} blocks. Through extensive evaluations, we find that the area, and power overhead of the \texttt{CoDec} module lies within 0.0013~mm$^2$ and 0.01mW across different compression ratios. This is $<0.03\%$ of the chiplet area and power consumption and hence negligible.

\subsection{Hardware Efficiency and Performance Tradeoff}
% \vspace{-1.7mm}
As shown in Fig.~\ref{fig:acc}(a)-(c), \ourwork substantially improves compute density over the baseline across all evaluated datasets. As $F$ increases from 4 to 32, the TOPS/$\text{mm}^2$ improvement scales from 2.2$\times$ to 3.3$\times$ on CIFAR-10 and from 2.2$\times$ to 3.0$\times$ on ImageNet-100. The gains are even greater on the event-driven DVS128 Gesture dataset, increasing from 3.8$\times$ at $F=4$ to 7.7$\times$ at $F=32$.

\par Furthermore, Fig.~\ref{fig:acc}(a)-(c) demonstrates the favorable accuracy-efficiency tradeoff achieved by \ourwork. At $F=8$, \ourwork surpasses the baseline on ImageNet-100 and DVS128 Gesture, achieving accuracies of 83.66\% and 98.26\%, respectively. On CIFAR-10, it achieves 93.66\% accuracy at $F=4$. Overall, the results demonstrate that \ourwork consistently improves system throughput, compute density, and area efficiency while maintaining comparable or superior accuracy across the evaluated compression factors.

% As shown in Fig~\ref{fig:acc}(a)-(c), \ourwork-Transformer achieves a TOPS/$\text{mm}^2$ gain of 55.4\% ($F$ = 4) to 70\% ($F$ = 32) and 55.5\% ($F$ = 4) to 66.6\% ($F$ = 32) over the baseline, on CIFAR 10 and ImageNet-100 respectively. Similarly, \ourwork-Transformer also obtains a 74.1\% ($F$ = 4) to 87\% ($F$ = 32) TOPS/$\text{mm}^2$ gain on the event-driven DVS128 Gesture dataset.
% \par Furthermore, Fig.~\ref{fig:acc}(a)-(c) highlights the remarkable accuracy tradeoff shown by \ourwork-Transformer along with the processing performance gains. The \ourwork-Transformer outperforms the baseline on ImageNet-100 and DVS128 Gesture, achieving accuracies of 83.66\% ($F$ = 8) and 98.26\% ($F$ = 8) respectively. On the CIFAR 10 dataset, \ourwork-Transformer achieves an accuracy of 93.66\% ($F$ = 4). From the experimental results, we can find that \ourwork-Transformer variants showcase higher system throughput, compute density and area efficiency in comparison to the baseline, while also maintaining superior or comparable performance in terms of achieved accuracy across varying compression factors. 
\vspace{-0.7mm}
\par The increase in compute density observed in Fig.~\ref{fig:acc}(a)-(c) is jointly enabled by \ourwork compression and the \texttt{CoDec} module. As seen in Fig.~\ref{fig:latency}(a)-(c), \ourwork compression significantly reduces the LIF membrane state memory requirement by 4$\times$ ($F$ = 4) to 32$\times$ ($F$ = 32) across different datasets. This directly translates to the reduction in the \texttt{LIF membrane state memory} chiplet size ultimately lowering the system area. As detailed in Section~\ref{sec:exp_setup}, the \texttt{CoDec} module accounts for less than 0.03\% of the total chip area, making its overhead negligible relative to the substantial reduction in LIF memory chiplet area enabled by \ourwork compression. Additionally, the \texttt{CoDec} module restricts membrane potential values within the chiplet while only transmitting and fetching compressed membrane states over the interposer, thereby significantly reducing the communication over the interposer. This reduction minimizes compute-tile stalls caused by membrane-state fetches, thereby improving hardware utilization and processing throughput while reducing total latency by 2.16$\times$-3.34$\times$ across the evaluated datasets.

\subsection{Comparison to Prior Works}

\begin{table}[htbp]
\caption{Qualitative comparison of \ourwork to prior LIF optimization techniques.} \vspace{-2mm}
\begin{center}
%\resizebox{0.48\textwidth}{!}{%
\begin{tabular}{|c|c|c|}
\hline
\textbf{\makecell{Work}}  & \textbf{\makecell{Platform}} & \textbf{\makecell{Objective}}\\
% \cline{2-4} 
\hline
%\textbf{}  & & \\
%\hline
Sharing-LIF \cite{kim2023sharing} & Software & \makecell[c]{Algorithmic optimization to share \\ membrane states across SNN layers}\\
\hline
MINT \cite{yin2024mint} &  \makecell{Digital \\ Monolithic} & \makecell[c] {Extreme membrane state quantization \\ \& Multiplier Optimization}  \\
\hline
DISTIL \cite{pal2026distil} & Chiplet & \makecell[c]{Chiplet and SNN-aware LIF allocation \\ \& sharing} \\
\hline
SpikeLet \cite{lu2026spikelet} & Chiplet & \makecell[c]{Chiplet-aware parallelized\\dataflow for latency reduction. } \\
\hline
\textbf{\ourwork}  & \textbf{Chiplet} & \textbf{\makecell[c]{Extreme membrane state compression\\ \& chiplet architecture optimization.}} \\
\hline
\end{tabular}
%%
%}
\vspace{-3mm}
\label{tab:qualitative}
\end{center}
\end{table}

\vspace{-3mm}
\begin{figure}[htbp]
    \centering
    \includegraphics[width=\linewidth]{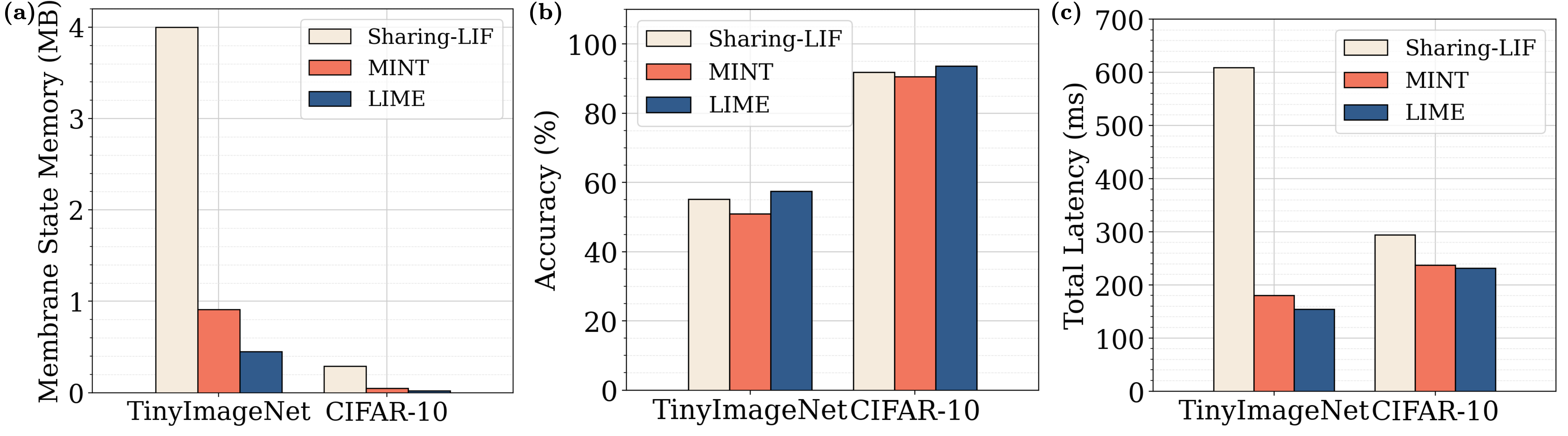}
    \caption{Figure comparing (a) Membrane state memory, (b) Accuracy and (c) Total latency of \ourwork with prior monolithic (MINT \cite{yin2024mint}) and software-based (Sharing-LIF \cite{kim2023sharing}) works.}
    \vspace{-4mm}
    \label{fig:comparison}
\end{figure}

% \begin{figure}[htbp]
%     \centering
%     \begin{subfigure}[b]{0.24\textwidth}
%         \centering
%         \includegraphics[width=\textwidth]{new mono comp a (4).png}
%         \caption{}
%         \label{fig:first_comp}
%     \end{subfigure}
%     \hfill
%     \begin{subfigure}[b]{0.24\textwidth}
%         \centering
%         \includegraphics[width=\textwidth]{new mono comp b (4).png}
%         \caption{}
%         \label{fig:second_comp}
%     \end{subfigure}
%     \caption{Figure comparing (a) Accuracy and (b) Membrane state memory of \ourwork with prior monolithic (MINT \cite{yin2024mint}) and software-based (Sharing-LIF \cite{kim2023sharing}) optimization works.}
%     \label{fig:comparison}
% \end{figure}

% \begin{figure}[htbp]
%     \centering
%     \begin{subfigure}[b]{0.24\textwidth}
%         \centering
%         \includegraphics[width=\textwidth]{chiplet based comp a.png}
%         \caption{}
%         \label{fig:first_comp_chip}
%     \end{subfigure}
%     \hfill
%     \begin{subfigure}[b]{0.24\textwidth}
%         \centering
%         \includegraphics[width=\textwidth]{chiplet based comp b.png}
%         \caption{}
%         \label{fig:second_comp_chip}
%     \end{subfigure}
%     \caption{Comparison to chiplet-based prior works . (a) Communication latency and (b) membrane state memory utilization comparison between LIME and prior chiplet-based methods.}
%     \label{fig:chiplet based comparison}
% \end{figure}

\begin{figure}[htbp]
    \centering
    \includegraphics[width=0.9\linewidth]{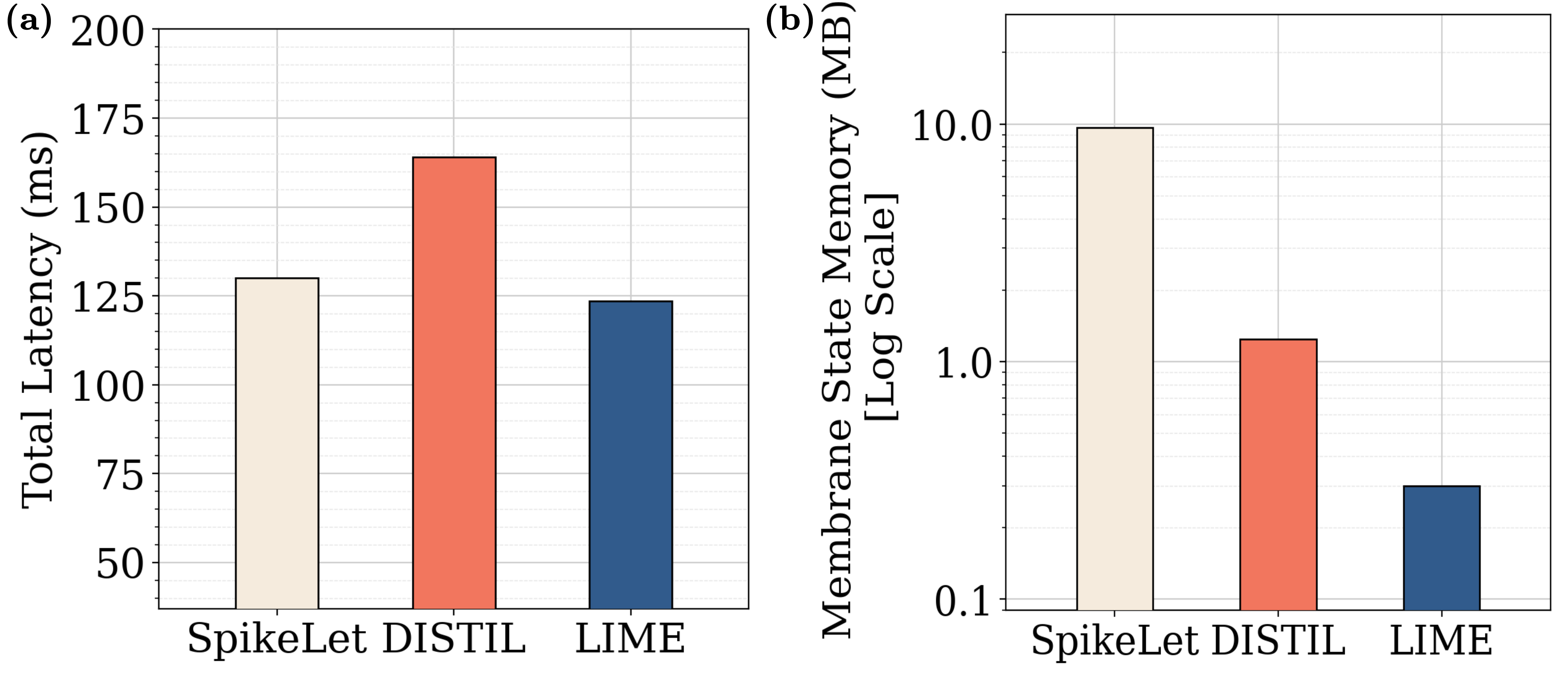}
    \caption{(a) Total latency and (b) membrane state memory comparison between LIME and prior chiplet-based methods.}
    \vspace{-3mm}
    \label{fig:chiplet based comparison}
\end{figure}

\noindent \textbf{Comparison with Monolithic-based Prior Works:} We benchmark \ourwork against the following prior monolithic chip-based SNN implementations: Sharing-LIF \cite{kim2023sharing} and MINT \cite{yin2024mint}, across CIFAR 10 and TinyImageNet datasets on VGG-16 framework. As discussed in Table \ref{tab:qualitative}, Sharing-LIF \cite{kim2023sharing} is an algorithm-only membrane state sharing mechanism across SNN layers and channels to reduce the membrane state memory utilization. MINT \cite{yin2024mint} uses a quantization algorithm to quantize membrane states and develop multiplier-less processing elements to take care of the LIF operations. Nevertheless, both works provide only limited reductions in LIF membrane state memory. Sharing-LIF is constrained by the small number of layers that support membrane-state sharing, whereas MINT is limited by the available quantization dimensions within the network. In contrast, \ourwork exploits spatial locality among membrane states to enable aggressive compression. As shown in Fig.~\ref{fig:comparison}(a), this approach reduces memory utilization by 2$\times$-8$\times$ compared with prior works.
Additionally, leveraging the spatial locality also leads to better accuracy compared to these approaches as shown in Fig.~\ref{fig:comparison}(b). Furthermore, since neither prior approach is designed for chiplet architectures, they cannot simultaneously reduce LIF membrane-state storage and NoI communication overhead. Specifically, both require communicating membrane-state values for all neurons. In contrast, \ourwork combines chiplet-aware membrane-state compression with a local \texttt{CoDec} module that compresses neuron states before storage and communication, thereby decoupling membrane-state management from spike computation. Consequently, \ourwork substantially reduces total latency compared with prior work, as shown in Fig.~\ref{fig:comparison}(c).

% Fig.~\ref{fig:comparison}(a) shows the 8$\times$ and 2$\times$ reduction in membrane state memory utilization of \ourwork compared to prior works as a result of integrating membrane state compression in \texttt{CoDec} module. 
% Additionally, \ourwork maintains spatial locality by compressing membrane states of neighboring local neuron groups, thus achieving better accuracy compared to these approaches as shown in Fig.~\ref{fig:comparison}(b).
% We can observe from the membrane state memory reduction analysis provided in Fig.~\ref{fig:comparison}(b) that, when compared to the prior approaches: Sharing-LIF and MINT that achieve a maximum reduction of 66\% and 93.75\% on membrane state memory respectively, CLIF achieves a membrane state memory reduction of 96.87\% without a considerable drop in accuracy.

% \begin{figure}[htbp]
%     \centering
%     \includegraphics[width=\linewidth]{chiplet comparison.png}
%     \caption{Comparison to chiplet-based prior works . Communication latency and membrane state memory utilization comparison between CLIF and prior chiplet-based methods.}
%     \label{fig:chiplet based comparison}
% \end{figure}

\noindent \textbf{Chiplet-based Prior Works:} In order to mitigate the scalability limitations of monolithic chip architectures, recent works such as DISTIL \cite{pal2026distil} and SpikeLet \cite{lu2026spikelet} have analyzed the implementation of SNNs on chiplet-based architectures.
DISTIL \cite{pal2026distil} performs static-time LIF memory sharing and allocation among SNN layers to reduce the LIF memory overhead. However, due to LIF sharing, layers are processed sequentially incurring increased latency. In contrast, SpikeLet \cite{lu2026spikelet} employs a hierarchical transmission interconnect design that decouples intra- and inter-chiplet communications along with a spatial-temporal parallel dataflow to address communication latency. Nevertheless, this latency reduction increases LIF memory utilization because the membrane states of multiple concurrently executing layers must be buffered and accessed. Additionally, prior chiplet-based works merely manage the dataflow and LIF memory resources without actually reducing the inherent storage requirements of LIF membrane states. Consequently, these approaches retain a fundamental tradeoff between LIF memory capacity and execution latency. \ourwork eliminates this tradeoff by combining LIF membrane-state compression with local runtime compression and decompression through the \texttt{CoDec} module. Consequently, it reduces memory utilization and total latency by minimizing the volume of membrane-state data stored and transmitted as shown in Fig. \ref{fig:chiplet based comparison}.

% reduces NoI communications between the chiplet and the LIF memory by a factor of $F$. This enables \ourwork to significantly reduce the membrane state memory utilization while also tackling the communication latency issue, as shown in Fig.~\ref{fig:chiplet based comparison}.

% (Bcoz CLIF maintains spatial locality, it achieves better acc at significantly low mem state memory compared to these approaches as shown in Fig.~\ref{fig:comparison}.) 

\subsection{\ourwork's Scalability across Different System Sizes}

\vspace{-3mm}
\begin{figure}[h!]
    \centering
    \includegraphics[width=0.5\linewidth]{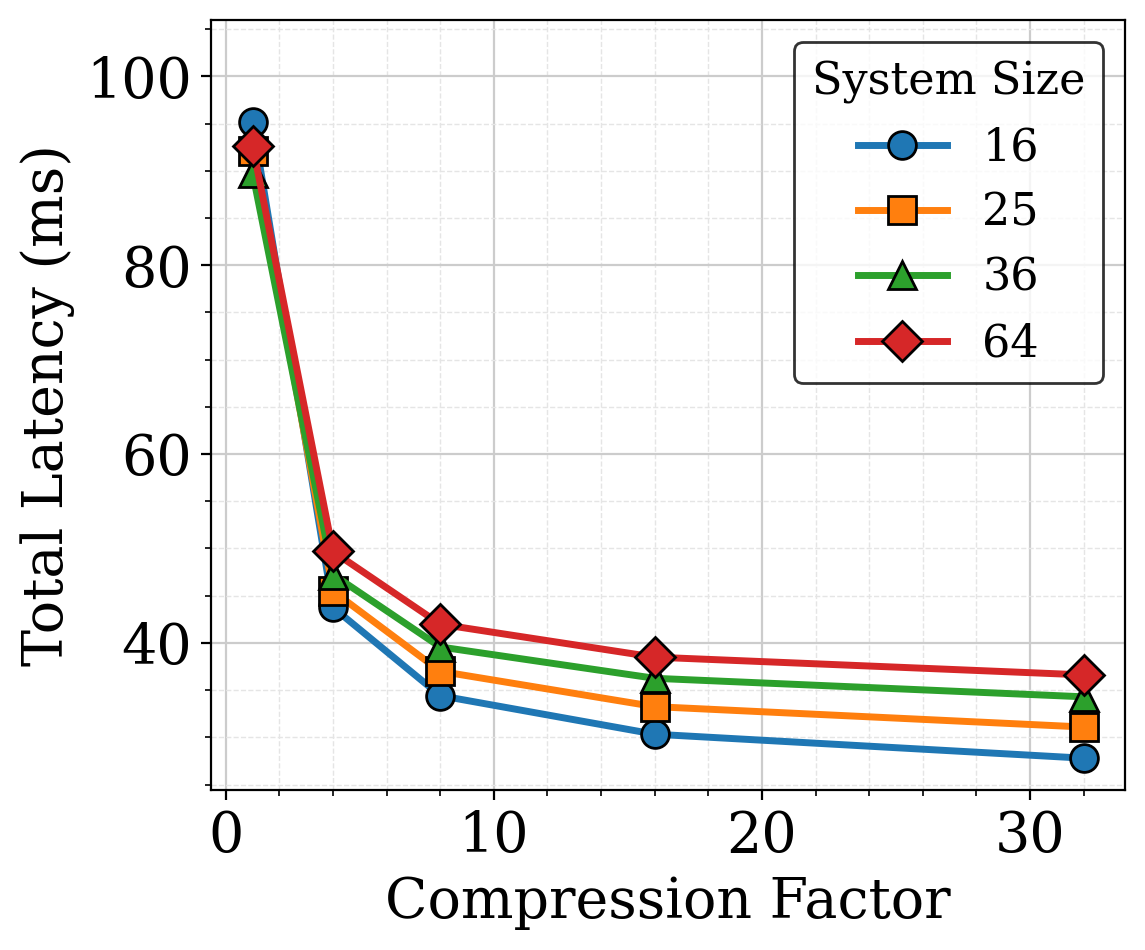}
    \caption{Scalability of \ourwork across different chiplet system sizes for an ImageNet-100-based Spike-driven transformer. }
    \vspace{-2mm}
    \label{fig:system size}
\end{figure}

To demonstrate the scalability of \ourwork across different chiplet-system sizes, the number of compute tiles and PEs per chiplet were varied. Smaller chiplets housing limited number of PEs required larger chiplet system sizes and inter-chiplet communications and vice-versa. As shown in Fig.~\ref{fig:system size}, due to membrane state compression and communication reduction over the interposer, \ourwork leads to $>1.5\times$ reduction in end-to-end latency across different chiplet-system sizes.

\section{Conclusion}
% In this paper, we highlight the LIF membrane state memory and communication bottleneck of chiplet implementations of SNNs, and present the LIF compression and micro-architecture design (LIME) to tackle the same. 
% % LIME integrates a \texttt{CoDec} module into the chiplet architecture to handle the on-the-fly compression and decompression of LIF membrane states during memory accesses. 
% LIME integrates a \texttt{CoDec} module into the chiplet architecture that compresses and decompresses LIF membrane states while storing and retrieving it from the memory respectively. Subsequently, the \texttt{CoDec} module decouples the LIF membrane state memory from the spike processing logics, reducing the NoI communication latency. In our experiments, LIME achieves similar performance while significantly reducing membrane state memory and communication latency compared to the baseline.
% \\\\
In this work, we identify the fundamental tradeoff between LIF membrane-state storage and interposer communication in chiplet-based SNN systems. To overcome this limitation, we propose LIME, a unified algorithm-hardware co-design framework that exploits the inherent spatial redundancy in LIF membrane states to compress them before storage and communication. LIME integrates a local \texttt{CoDec} micro-architecture for dynamic compression and decompression, decoupling spike processing from the dedicated LIF memory chiplet and substantially reducing inter-chiplet NoI traffic. Comprehensive evaluations across static and event-based workloads demonstrate that LIME reduces membrane-state memory by more than 16$\times$ and total system latency by 2$\times$, while maintaining iso-accuracy with uncompressed SNN baselines.

\printbibliography
\end{document}